\documentclass[10pt,twocolumn,letterpaper]{article}

\usepackage{wacv}              % To produce the CAMERA-READY version
\usepackage{algorithm}
\usepackage{tabularx}
\usepackage{graphicx}
\usepackage{amsmath}
\usepackage{amssymb}
\usepackage{booktabs}
\usepackage{makecell}
\usepackage{comment}
\usepackage{xcolor}
\usepackage[accsupp]{axessibility}

\newcommand{\ourso}{\texttt{MotionVIC} (ours)\xspace}
\newcommand{\ours}{\texttt{MotionVIC}\@\xspace}

\newcommand{\oursd}{\texttt{MVCrowd}\@\xspace}

\ifx \submission \undefined
\definecolor{DarkGreen}{rgb}{0.00, 0.40, 0.00}
\definecolor{Red}{rgb}{1.0, 0.0, 0.0}

\else

\fi

\usepackage{pifont}
\newcommand{\xmark}{\ding{55}}
\definecolor{checkmark}{HTML}{305AFF}
\definecolor{xmark}{HTML}{E62020}
\newcommand{\ccheck}{{\textcolor{checkmark}{\large\checkmark}}}
\newcommand{\ccross}{{\textcolor{xmark}{\large\xmark}}}

\usepackage[pagebackref,breaklinks,colorlinks]{hyperref}

\usepackage[capitalize]{cleveref}
\crefname{section}{Sec.}{Secs.}
\Crefname{section}{Section}{Sections}
\Crefname{table}{Table}{Tables}
\crefname{table}{Tab.}{Tabs.}

\usepackage{multirow}

\def\wacvPaperID{1016} % *** Enter the WACV Paper ID here
\def\confName{WACV}
\def\confYear{2027}

\begin{document}

\title{
MotionVIC: Privacy-Enhanced Video Individual Counting with Edge and Motion Vector Sensing
}

\author{
Shang-Fu Chen$^{1,*}$ \quad
Tsung-Han Lin$^{2,*}$ \quad
Wen-Huang Cheng$^{1,3}$ \quad
Kai-Lung Hua$^{2,4}$\\[0.5em]
$^{1}$National Taiwan University \quad
$^{2}$National Taiwan University of Science and Technology\\
$^{3}$VinUniversity \quad
$^{4}$Microsoft\\[0.5em]
}

\maketitle

{\renewcommand{\thefootnote}{*}\footnotetext{Equal contribution.}}

%%%%%%%%% ABSTRACT
\begin{abstract}
Video Individual Counting (VIC) aims to count the total number of unique pedestrians appearing in a video.
Existing VIC datasets, however, rely on photometric imagery that retains identifiable appearance.
We introduce \oursd, to our knowledge the first appearance-free VIC dataset and benchmark, consisting only of sparse edge maps and 2D motion-vector (MV) fields.
It contains 34.5K frames and 306K pedestrian annotations across 18 indoor and outdoor scenes.
Benchmarking representative MOT and VIC methods on \oursd reveals a core challenge, which we term \emph{cross-frame association ambiguity}: without photometric appearance, pedestrian correspondence becomes substantially more difficult.
To address this challenge, we propose \ours, a motion-driven VIC framework that explicitly exploits the retained MV field for cross-frame association.
\emph{Motion-Guided Deformable Cross-Attention (MG-DCA)} guides cross-frame feature sampling toward motion-projected locations.
A \emph{Motion-Aware Descriptor Encoder (MADE)} then encodes MV direction and magnitude into pedestrian descriptors, while \emph{Geometry-Aware Flow Reasoning (GAFR)} incorporates motion-derived geometry into optimal-transport matching.
Together, these components exploit motion at the feature, descriptor, and matching levels.
\ours outperforms all evaluated MOT and VIC methods across all three counting metrics, demonstrating that sensor-observed motion can support reliable VIC without photometric appearance.
Project page: \url{https://shangfuu.github.io/MotionVIC/}.
\end{abstract}

%%%%%%%%% BODY TEXT
\section{Introduction}
\label{sec:intro}
Crowd counting is a fundamental task in crowd analysis, with applications in crowd monitoring~\cite{yang2022improving,liu2019context}, intelligent transportation~\cite{ople2023controllable,suzuki2018anticipating}, and video surveillance~\cite{shahid2022spatiotemporal,wu2024open}. While most existing studies estimate how many people are visible in a single frame~\cite{zhang2016single,li2018csrnet,liu2019context,ma2019bayesian,wang2020dmcount,song2021rethinking}, many pedestrian-flow applications require knowing how many \emph{distinct} individuals appear over time. Video Individual Counting (VIC) addresses this problem by counting each pedestrian exactly once~\cite{han2022drnet}, making reliable cross-frame association essential.
Recent VIC methods improve temporal reasoning through optimal-transport matching~\cite{han2022drnet}, density-based flow estimation~\cite{wan2024fmdc}, weak or self-supervised learning~\cite{liu2024wvic,huang2025vicssl}, and more flexible correspondence modeling~\cite{fan2025video,zhu2025oman,lu2026crowded}. Multi-object tracking (MOT)~\cite{sundararaman2021tracking,zhang2022bytetrack,aharon2022botsort,cao2023ocsort} provides another solution by maintaining pedestrian identities over time. However, these approaches are developed around conventional photometric imagery, where appearance provides strong cues for distinguishing individuals across frames.
Privacy-enhanced sensing~\cite{pittaluga2015privacy,pittaluga2017precapture,lin2023sparse} suppresses such identifiable appearance at acquisition time, leaving sparse structural observations that make appearance-based association substantially more ambiguous. Existing VIC benchmarks do not evaluate this sensing regime.

\begin{figure*}[ht!]
    \centering
    \includegraphics[width=0.99\linewidth]{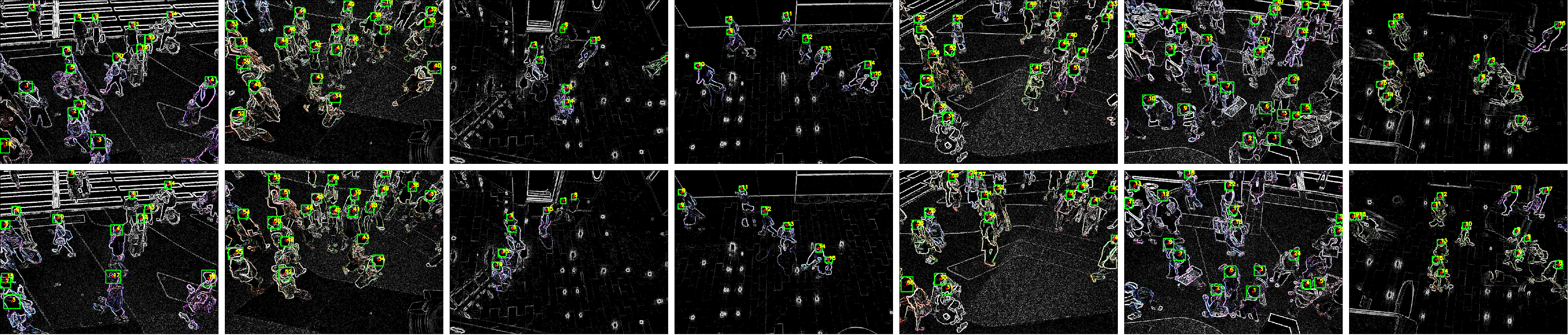}
    \vspace{-.9em}
    \caption{Annotated samples from the \oursd dataset. From left to right, the sequences are MV-01, MV-07, MV-04, MV-05, MV-02, MV-28, and MV-27. MV-04, MV-05, and MV-27 are indoor scenes, while the remaining sequences are outdoor scenes.}
    \label{fig:mvcrowd_vis}
    \vspace{-1em}
\end{figure*}

To bridge this gap, we introduce \oursd, the first VIC dataset and benchmark, to the best of our knowledge, captured directly using a Motion Vector Sensor (MVS). The sensor outputs sparse edge maps together with 2D motion-vector (MV) fields, retaining structural and motion information while suppressing photometric appearance. \oursd contains 34.5K frames and 306K pedestrian annotations across 18 indoor and outdoor scenes. Some annotated samples are shown in Fig.~\ref{fig:mvcrowd_vis}.
We further benchmark representative MOT~\cite{sundararaman2021tracking,zhang2022bytetrack,aharon2022botsort,cao2023ocsort,liu2023sparsetrack} and VIC~\cite{han2022drnet,wan2024fmdc,fan2025video} methods on \oursd. 
The results expose a challenge we term \textbf{\emph{cross-frame association ambiguity}}: without photometric appearance, pedestrians become harder to distinguish across frames.
Simply providing edge and MV channels to an existing VIC model is insufficient, as conventional feature extraction does not explicitly exploit the directional and geometric structure of the MV field.

To address this challenge, we propose \ours, a motion-driven VIC framework that exploits the sensor-observed MV field at three stages of cross-frame association. 
First, we propose \emph{Motion-Guided Deformable Cross-Attention (MG-DCA)} to guide where cross-frame correspondences should be sought. MG-DCA anchors feature sampling at MV-projected locations and refines them with learned residual offsets. Applied to the shared backbone features, it benefits both pedestrian localization and association.
Second, we introduce \emph{Motion-Aware Descriptor Encoder (MADE)} to strengthen pedestrian representations with explicit motion cues. While MG-DCA uses motion to decide where to look in the paired frame, MADE encodes MV direction and magnitude into dense descriptor features, making each pedestrian's own motion an explicit signal for association.
Third, we introduce \emph{Geometry-Aware Flow Reasoning (GAFR)} to reduce ambiguity in the final matching stage. GAFR projects each pedestrian according to its observed motion and incorporates the resulting geometric consistency into optimal-transport matching~\cite{sarlin2020superglue,han2022drnet}.
Together, \ours exploits motion at the cross-frame feature, descriptor, and matching levels.
Extensive experiments on \oursd show that \ours achieves the best performance across all three video-level counting metrics, while the ablation study verifies the complementary contributions of the proposed components.
These results demonstrate that although the MVS suppresses photometric appearance, its MV field retains structured motion cues that can be effectively exploited for reliable cross-frame association and VIC.
Our main contributions are summarized as follows:

\begin{itemize}
    \item We introduce \oursd, the first appearance-free VIC dataset and benchmark, to the best of our knowledge. It is represented only by sparse edge maps and 2D MV fields, together with representative MOT and VIC baselines.
    
    \item We propose \ours, a motion-driven VIC framework designed to address \emph{cross-frame association ambiguity} without photometric appearance.
    
    \item We introduce three motion-aware components for different stages of association: MG-DCA uses motion-projected locations to guide cross-frame feature interaction, MADE encodes MV direction and magnitude into pedestrian descriptors, and GAFR incorporates motion-derived geometric consistency into optimal-transport matching.
\end{itemize}

\section{Related Work}
\label{sec:related_work}

\noindent\textbf{Video Crowd Datasets.}
Most crowd-counting benchmarks, such as UCF\_CC\_50~\cite{idrees2013multi}, ShanghaiTech~\cite{zhang2016single}, UCF-QNRF~\cite{idrees2018composition}, and NWPU-Crowd~\cite{wang2020nwpu}, contain independently annotated images and therefore support only frame-level counting. Video datasets including UCSD~\cite{chan2008privacy}, Mall~\cite{chen2012feature}, FDST~\cite{fang2019locality}, and DroneCrowd~\cite{wen2021detection} introduce temporal observations, while CroHD~\cite{sundararaman2021tracking} and VSCrowd~\cite{li2022video} further provide cross-frame trajectories that enable individual-level reasoning. VSCrowd, referred to as SenseCrowd in subsequent VIC work~\cite{han2022drnet,liu2024wvic}, and CroHD have become common benchmarks for VIC. More recent datasets extend the task to moving cameras. UAVVIC~\cite{liu2024wvic} provides UAV videos with group-level flow supervision, and MovingDroneCrowd~\cite{fan2025video} targets dense crowds observed from fast-moving drones. Despite these advances, most existing VIC benchmarks are recorded as RGB video. Privacy-enhanced sensing has instead been explored at the acquisition level~\cite{pittaluga2015privacy,pittaluga2017precapture,lin2023sparse}, but existing datasets under this sensing paradigm do not address crowd-level identity association. In contrast, \oursd establishes VIC directly on edge and MV signals, without relying on photometric appearance cues.

\noindent\textbf{Cross-Line Counting and Multi-Object Tracking.}
Before VIC, pedestrian flux was commonly estimated using cross-line counting or multi-object tracking. Cross-line methods~\cite{cong2009flow,ma2013crossing,zhao2016crossing} count pedestrians crossing a predefined line, making them effective for constrained traffic flows but less suitable for unrestricted motion in open scenes. MOT provides a more general alternative by associating detections into trajectories and counting unique identities~\cite{zhang2021fairmot,sundararaman2021tracking,zhang2022bytetrack,aharon2022botsort,cao2023ocsort}. However, dense crowds, occlusion, and missing detections can lead to fragmented trajectories and identity switches. VIC avoids requiring complete long-term trajectories and instead estimates unique pedestrians from cross-frame crowd correspondence.

\noindent\textbf{Video Individual Counting.} 
VIC aims to count every distinct pedestrian appearing in a video exactly once, requiring temporal reasoning to distinguish persistent individuals from newly entering pedestrians. DRNet~\cite{han2022drnet} formalized this task by decomposing the video-level count into the initial population and subsequent pedestrian inflows, using density-based localization and differentiable optimal transport for cross-frame association. Subsequent works improve different aspects of this formulation through prototype-guided reasoning~\cite{li2024pdtr}, density-based flow estimation~\cite{wan2024fmdc}, weak supervision~\cite{liu2024wvic}, self-supervised correspondence learning~\cite{huang2025vicssl}, and moving-camera modeling~\cite{fan2025video}. Recent approaches further improve correspondence through one-to-many matching and spatial-temporal displacement constraints~\cite{zhu2025oman,lu2026crowded}, as well as density-adaptive matching with temporal context~\cite{dai2026temporal}.
However, these methods are developed for RGB video, where cross-frame association benefits from appearance-rich features. Without appearance, feature similarity becomes less discriminative and per-frame descriptors provide limited motion information. Cross-frame aggregation also lacks an explicit cue for locating corresponding pedestrians. 
Existing spatial constraints can reduce matching ambiguity, but they do not exploit motion observed directly at each image location. 
In contrast, \ours explicitly exploits the sensor-observed MV field in descriptor encoding, cross-frame feature sampling, and geometry-aware flow reasoning, enabling motion-driven identity association without relying on photometric appearance.

\section{MVCrowd Dataset}
\label{sec:mvcrowd}

Existing video crowd datasets are predominantly captured using conventional photometric imaging, preserving rich appearance information throughout the sensing pipeline. While recent datasets have substantially advanced crowd counting, localization, tracking, and VIC, none considers VIC when photometric appearance is unavailable.
To study this setting, we introduce \oursd, the first VIC dataset and benchmark, to the best of our knowledge, captured directly with a Motion Vector Sensor (MVS). \oursd contains 18 indoor and outdoor video sequences with 34,484 frames and 306,405 pedestrian annotations.

\begin{figure*}[t]
    \centering
    \includegraphics[width=0.98\linewidth]{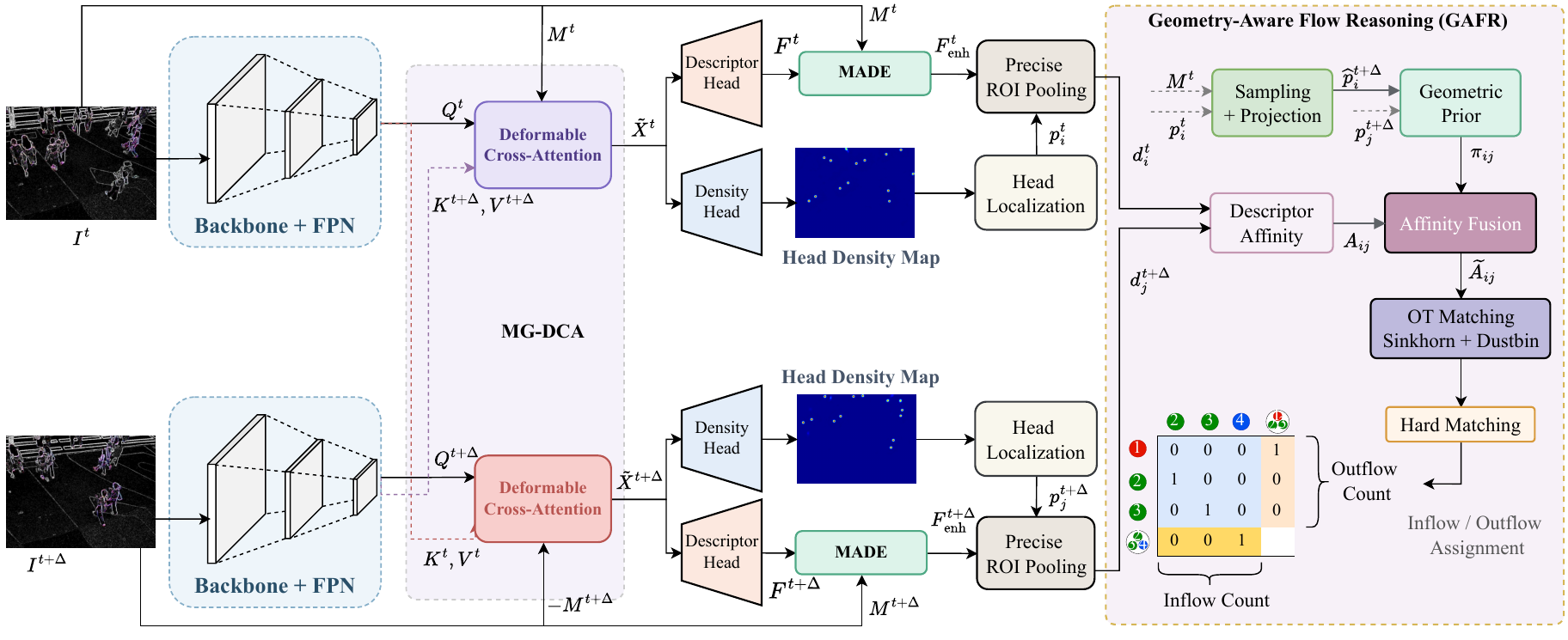}
    \vspace{-1em}
    \caption{Overview of \ours, which exploits motion at the feature, descriptor, and matching levels. MG-DCA first enhances the backbone features through motion-guided cross-frame interaction. The enhanced features $\tilde{X}$ feed a density head for head localization and a descriptor head for dense features. MADE injects motion cues into the descriptor features. GAFR then fuses descriptor affinity with an MV-derived geometric prior for optimal-transport matching, followed by hard assignment to estimate pedestrian inflow and outflow. All modules in the $t$ and $t{+}\Delta$ branches share weights.}
    
    \vspace{-.5em}
    \label{fig:framework}
\end{figure*}

\noindent \textbf{Data Collection.}
All sequences are captured using a single MVS operating at a spatial resolution of $640\times480$, a frame rate of 30 FPS, and a horizontal field of view of $60^{\circ}$, following the sensor configuration in~\cite{lin2023sparse}. 
At each frame, the sensor directly produces an edge map $E$ and a 2D motion-vector field represented by its horizontal and vertical components, $\mathrm{MV}_x$ and $\mathrm{MV}_y$.
These three channels constitute the complete input to our benchmark, with no RGB images used for training or evaluation.
Unlike conventional image sensors, the MVS retains primarily structural boundaries and local motion while discarding color, texture, and absolute intensity information. Its output is also highly sparse. Lin~\textit{et al.}~\cite{lin2023sparse} report sparsity levels of approximately $96\%$ for edge images and $99\%$ for motion-vector images. Their privacy evaluation further shows that the sparse edge representation substantially reduces face-recognition and human-identification performance compared with conventional imagery. We therefore use the MVS output directly rather than applying post-hoc anonymization, making \oursd an appearance-free benchmark by construction.

\begin{table}[t]
  \caption{Comparison of representative video crowd datasets. 
  Unlike existing photometric benchmarks, \oursd is captured directly using a Motion Vector Sensor with only edge and motion-vector (MV) signals.}
  \label{tab:dataset_summary}
  \vspace{-1em}
  \centering
  \resizebox{\columnwidth}{!}{%
  \begin{tabular}{@{}lcccc@{}}
    \toprule
    Dataset & Modality & Resolution & \#Frames & \#Ann. \\
    \midrule
    UCSD~\cite{chan2008privacy}
      & Grayscale & $238\times158$ & 2,000 & 49,885 \\
    Mall~\cite{chen2012feature}
      & RGB & $640\times480$ & 2,000 & 62,316 \\
    WorldExpo~\cite{zhang2015cross}
      & RGB & $576\times720$ & 3,980 & 199,923 \\
    FDST~\cite{fang2019locality}
      & RGB & $1920\times1080$ & 15,000 & 394,081 \\ 
    DroneCrowd~\cite{wen2021detection}
      & RGB & $1920\times1080$ & 33,600 & 4,864,280 \\
    CroHD~\cite{sundararaman2021tracking}
      & RGB & $1920\times1080$ & \makecell{11,463} & 2,276,838 \\
    VSCrowd~\cite{li2022video}
      & RGB & $1920\times1080$ & \makecell{62,938} & 2,344,276 \\
    UAVVIC~\cite{liu2024wvic}
      & RGB & \makecell{$3840\times2160$,\\$1920\times1080$}
      & \makecell{5,396} & 398,158 \\
    MovingDroneCrowd~\cite{fan2025video}
      & RGB & 720p--4K & \makecell{4,940} & 325,542 \\
    \midrule
    \textbf{\oursd (Ours)}
      & \textbf{Edge + MV} & $640\times480$
      & \makecell{{34,484}} & {306,405} \\
    \bottomrule
  
  \end{tabular}%
  }
  \vspace{-1em}
\end{table}

\noindent \textbf{Annotation and Dataset Statistics.}
Each visible pedestrian is annotated frame by frame with a head bounding box and a consistent identity within each video sequence. The head centers provide point-level supervision for crowd localization and density estimation, while the identity labels establish cross-frame correspondences required for VIC. From these annotations, pedestrian inflow and outflow between sampled frames can be derived according to whether an identity appears in one or both frames.
In total, \oursd contains 34,484 frames and 306,405 head annotations across 18 videos, covering both indoor and outdoor scenes. 
We split the 18 sequences into 7 training, 3 validation, and 8 test sequences, as detailed in Table~\ref{tab:dataset_detail}. Table~\ref{tab:dataset_summary} compares \oursd with representative video crowd datasets.
Early benchmarks such as UCSD~\cite{chan2008privacy}, Mall~\cite{chen2012feature}, WorldExpo~\cite{zhang2015cross}, and FDST~\cite{fang2019locality} primarily target video crowd counting under fixed-camera settings. DroneCrowd~\cite{wen2021detection} extends video crowd analysis to aerial views and jointly supports counting, localization, and tracking. CroHD~\cite{sundararaman2021tracking} and VSCrowd~\cite{li2022video} further provide dense trajectory annotations that enable individual-level reasoning, while UAVVIC~\cite{liu2024wvic} and MovingDroneCrowd~\cite{fan2025video} extend VIC toward aerial and moving-camera scenarios. Despite their different scales, viewpoints, and acquisition conditions, these datasets rely on conventional photometric imagery. In contrast, \oursd provides only sparse edge and motion-vector signals, establishing a complementary benchmark for evaluating individual counting when photometric appearance cues are unavailable.

\section{Our Method - \ours}
\label{sec:method}

\subsection{Problem Formulation and Overview}
\label{sec:overview}

Video Individual Counting (VIC) aims to estimate the number of unique pedestrians appearing throughout a video sequence, with each individual counted only once.
Let $\mathcal{V}=\{I^t\}_{t=1}^{T}$ denote an input video containing $T$ sensor observations, where
$I^t=\{E^t,M^t\}$
consists of an edge map $E^t$ and a 2D motion-vector (MV) field
$M^t=(\mathrm{MV}_x^t,\mathrm{MV}_y^t)$.
For each frame, let
$\mathcal{P}^t=\{p_i^t\}_{i=1}^{N^t}$
denote the set of localized pedestrian points.
Given a frame pair, VIC determines which pedestrians persist across the two frames and which correspond to pedestrian inflow or outflow.
Following the standard VIC formulation~\cite{han2022drnet}, the final video-level count is obtained from the initial pedestrian count together with the accumulated inflow across sampled frame pairs.
Accurate VIC therefore depends critically on reliable pedestrian localization and cross-frame association.

An overview of \ours is illustrated in Fig.~\ref{fig:framework}.
Following the decompose-and-reason formulation~\cite{han2022drnet}, each MVS observation is first encoded by a shared VGG16-FPN feature extractor.
Given a pair of observations $I^t$ and $I^{t+\Delta}$ separated by a temporal interval $\Delta$, the edge map and two MV components of each frame are stacked as a three-channel input.
Before the two frames are decoded, \emph{Motion-Guided Deformable Cross-Attention (MG-DCA)} exchanges cross-frame information between their backbone features $X^t$ and $X^{t+\Delta}$ by sampling paired-frame features around motion-projected locations, yielding enhanced features $\tilde{X}^t$ and $\tilde{X}^{t+\Delta}$.
The enhanced features are then processed by two task-specific heads.
A \emph{density head} predicts a pedestrian density map, from which pedestrian locations are obtained, while a \emph{descriptor head} produces a dense descriptor feature map $F^t$ for cross-frame association.
\emph{Motion-Aware Descriptor Encoder (MADE)} further encodes the raw MV field into an explicit motion representation and fuses it with the corresponding descriptor feature map.
Using the pedestrian locations predicted by the density head, Precise RoI Pooling~\cite{jiang2018acquisition} extracts a descriptor for each pedestrian from the enhanced descriptor feature maps.
Finally, \emph{Geometry-Aware Flow Reasoning (GAFR)} combines descriptor affinity with an MV-derived geometric prior before differentiable optimal transport (OT), yielding cross-frame correspondences and the unmatched observations used to estimate pedestrian inflow and outflow.

\subsection{Motion-Guided Deformable Cross-Attention}
\label{sec:motion_attention}

Since the shared extractor encodes each frame independently, we introduce \emph{Motion-Guided Deformable Cross-Attention (MG-DCA)} to establish cross-frame interaction directly on the backbone features, so that both pedestrian localization and descriptor extraction benefit from paired-frame context.
MG-DCA uses the observed MV field to condition the queries and to estimate where corresponding content lies in the paired frame.
A learned residual offset then refines this motion-projected location.
Given the highest-resolution backbone features $X^t$ and $X^{t+\Delta}$ before FPN aggregation, we describe the $t\rightarrow t+\Delta$ direction, where $X^t$ provides the queries and $X^{t+\Delta}$ provides the reference features.

\noindent\textbf{Motion-conditioned query.}
Let $M^{t'}$ denote the MV field of frame $t$ resized to the feature resolution.
We embed $M^{t'}$ and inject it into the normalized query feature:
\begin{equation}
    Q^t
    =
    \mathcal{P}_{q}
    \left(
        \mathrm{LN}(X^t)
        +
        \mathcal{P}_{m}
        \left(
            \mathcal{E}_{\mathrm{mv}}(M^{t'})
        \right)
    \right),
    \label{eq:mgdca_query}
\end{equation}
where $\mathcal{E}_{\mathrm{mv}}$ is a lightweight convolutional MV embedding and $\mathcal{P}_{q}$ and $\mathcal{P}_{m}$ are $1\times1$ projections.

\begin{figure}[t!]
    \centering
    \includegraphics[width=.98\linewidth]{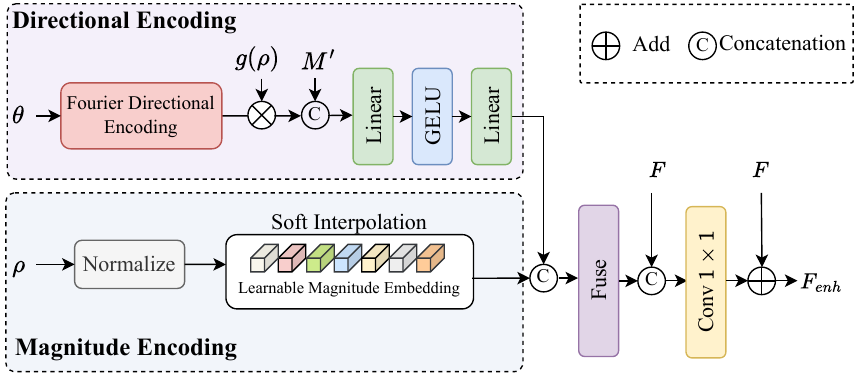}
    \vspace{-.7em}
    \caption{Overview of MADE. MV direction and magnitude are encoded with Fourier features and learnable embeddings, then fused with the descriptor feature $F$ to obtain $F_{\mathrm{enh}}$. }
    \label{fig:MADE}
    \vspace{-1em}
\end{figure}

\noindent\textbf{Motion-guided deformable sampling.}
For each reference-grid location $r$, the observed motion provides an initial cross-frame displacement, while a learned residual offset refines the sampling location:
\begin{equation}
    p^t(r)
    =
    r
    +
    \frac{\Delta}{\Delta_{\mathrm{ref}}}
    \mathbf{s}\odot\bar{M}^t(r)
    +
    o^t(r),
    \label{eq:mgdca_sampling}
\end{equation}
where $\bar{M}^t(r)$ is the MV pooled to the sampling-grid resolution,
$\Delta_{\mathrm{ref}}$ is the reference temporal interval,
and $\mathbf{s}$ is a learnable per-axis motion scale initialized from sensor calibration.
The residual offset $o^t(r)$ is predicted by a lightweight convolutional module from the query feature and local MV, allowing the sampling position to compensate for motion noise and deviations from the sensor-observed displacement.
The normalized reference feature is then bilinearly sampled at $p^t(r)$ and projected into keys and values:
\begin{equation}
\begin{aligned}
    K^{t+\Delta}
    &=
    \mathcal{P}_{k}
    \left(
        \mathcal{S}
        \left(
            \mathrm{LN}(X^{t+\Delta}),
            p^t
        \right)
    \right), \\
    V^{t+\Delta}
    &=
    \mathcal{P}_{v}
    \left(
        \mathcal{S}
        \left(
            \mathrm{LN}(X^{t+\Delta}),
            p^t
        \right)
    \right),
\end{aligned}
\label{eq:mgdca_kv}
\end{equation}
where $\mathcal{S}(\cdot,\cdot)$ denotes bilinear sampling.

\noindent\textbf{Cross-frame attention.}
The sampled features are aggregated by multi-head cross-attention:
\begin{equation}
    F_{\mathrm{att}}^{t\rightarrow t+\Delta}
    =
    \mathrm{softmax}
    \left(
        \frac{
            Q^t (K^{t+\Delta})^{\top}
        }{
            \sqrt{d_h}
        }
    \right)
    V^{t+\Delta},
    \label{eq:mgdca_attention}
\end{equation}
where $d_h$ is the per-head channel dimension.
The attention feature $F_{\mathrm{att}}^{t\rightarrow t+\Delta}$ is added back to $X^t$ through a residual projection, followed by a feed-forward residual block, yielding the enhanced feature $\tilde{X}^t$.
The reverse $t+\Delta\rightarrow t$ direction is computed symmetrically using the MV field observed at frame $t+\Delta$ with its sign inverted, yielding $\tilde{X}^{t+\Delta}$.
Both directions share the same MG-DCA weights.
The enhanced features $\tilde{X}^t$ and $\tilde{X}^{t+\Delta}$ are decoded by both the density head and the descriptor head.
The residual-offset and output projections are zero-initialized, allowing MG-DCA to progressively learn cross-frame corrections from the original backbone features.

\subsection{Motion-Aware Descriptor Encoder}
\label{sec:MADE}

MG-DCA uses motion to decide where to look in the paired frame, but the descriptors decoded from $\tilde{X}^t$ still encode each pedestrian's own motion only implicitly through the MV input channels, as generic feature extraction does not explicitly model the directional and magnitude structure of the sensor-observed motion.
We therefore introduce \emph{Motion-Aware Descriptor Encoder (MADE)}, which transforms the raw MV field into a dense motion representation for descriptor learning.
An overview of MADE is shown in Fig.~\ref{fig:MADE}.
Given an MV field
$M\in\mathbb{R}^{2\times H\times W}$,
we first resize it to the spatial resolution $h\times w$ of the descriptor feature map, yielding
$M'=(m_x,m_y)\in\mathbb{R}^{2\times h\times w}$.
At each spatial location, the motion magnitude $\rho$ and direction $\theta$ are computed as
\begin{equation}
    \rho = \sqrt{m_x^2 + m_y^2},
    \qquad
    \theta = \operatorname{atan2}(m_y,m_x),
\end{equation}
where $\operatorname{atan2}(\cdot,\cdot)$ preserves the quadrant of the motion direction.

\noindent\textbf{Directional encoding.}
The motion direction captures local displacement orientation but becomes unstable when the motion magnitude approaches zero.
We therefore construct a magnitude-gated Fourier directional encoding:
\begin{equation}
    \psi_{\mathrm{dir}}(\theta,\rho)
    =
    g(\rho)
    \left[
        \sin(2^k\theta),
        \cos(2^k\theta)
    \right]_{k=0}^{3},
\end{equation}
where $g(\rho)=\tanh(\rho/\tau)$ and $\tau$ is a learnable temperature.
The magnitude-dependent gate suppresses unreliable directional responses under near-zero motion while preserving directional information for larger displacements.
To retain the signed displacement along each spatial axis, the gated directional encoding is concatenated with the resized MV components:
\begin{equation}
    \phi_{\mathrm{dir}}
    =
    \mathcal{P}_{\mathrm{dir}}
    \left(
        [\psi_{\mathrm{dir}}(\theta,\rho);M']
    \right),
\end{equation}
where $[\cdot;\cdot]$ denotes channel-wise concatenation and
$\mathcal{P}_{\mathrm{dir}}$ is a two-layer MLP with a GELU activation.

\noindent\textbf{Magnitude encoding.}
Motion magnitude provides complementary information about displacement strength.
Since each MV component is normalized to $[-1,1]$, we logarithmically normalize $\rho$ to
$\tilde{\rho}\in[0,1]$
using the maximum possible magnitude $\sqrt{2}$.
We maintain $B$ learnable magnitude embeddings
$\{\mathbf{e}_b\}_{b=0}^{B-1}$
associated with uniformly spaced magnitude levels over $[0,1]$.
Mapping $\tilde{\rho}$ to the continuous embedding-index coordinate
$u=\tilde{\rho}(B-1)$,
the magnitude embedding is obtained by linearly interpolating between neighboring embeddings:
\begin{equation}
\begin{gathered}
    \phi_{\mathrm{mag}}
    =
    (1-\alpha)\mathbf{e}_{b}
    +
    \alpha\mathbf{e}_{\min(b+1,B-1)}, \\
    b=\lfloor u\rfloor,\qquad
    \alpha=u-b.
\end{gathered}
\end{equation}

\begin{table*}[ht!]
  \caption{Performance comparison and scene-level predictions on our MVCrowd dataset. The best and second-best results are indicated by \textbf{bold} and \underline{underline}, respectively.
  For scene-level predictions, rankings are determined by absolute error from the ground truth.
  }
  \label{tab:combined}
  \vspace{-.8em}
  \centering
  \resizebox{\textwidth}{!}{%
  \begin{tabular}{@{}lc ccc ccccccccc@{}}
    \toprule
    \multirow{3}{*}{Method}
      & \multirow{3}{*}{Venue}
      & \multicolumn{3}{c}{Overall Metrics}
      & \multicolumn{8}{c}{Scene-level Prediction} \\
    \cmidrule(lr){3-5} \cmidrule(l){6-13}
    & & MAE$\downarrow$ & RMSE$\downarrow$ & WRAE$\downarrow$
    & MV-21 & MV-22 & MV-23 & MV-24 & MV-25 & MV-26 & MV-27 & MV-28 \\
    & & & &
    & 109 & 111 & 35 & 119 & 42 & 45 & 66 & 166 \\
    \midrule
    HeadHunter~\cite{sundararaman2021tracking}
    & CVPR'21
    & 26.25 & 29.07 & 39.42
    & 76 & \underline{103} & 14 & 144
    & 21 & 31 & 18 & 206 \\
    ByteTrack~\cite{zhang2022bytetrack}
    & ECCV'22
    & 10.38 & 12.28 & 13.68
    & \textbf{116} & 121 & 37 & 127
    & 54 & 52 & 77 & 192 \\
    BOT-SORT~\cite{aharon2022botsort}
    & arXiv'22
    & 20.12 & 25.16 & 25.25
    & 125 & 126 & \underline{36} & 137
    & 53 & 71 & 84 & 222 \\
    OC-SORT~\cite{cao2023ocsort}
    & CVPR'23
    & 19.25 & 25.20 & 22.75
    & 124 & 122 & \underline{34} & 145
    & 48 & 69 & 80 & 223 \\
    SparseTrack~\cite{liu2023sparsetrack}
    & TCSVT'25
    & \underline{8.25} & \underline{10.45} & 11.67
    & \textbf{116} & \textbf{115} & \underline{34} & \underline{124}
    & 47 & 52 & 81 & 188 \\
    \midrule
    DRNet~\cite{han2022drnet}
    & CVPR'22
    & 11.16 & 14.69 & \underline{10.43}
    & 80.36 & 87.54 & 30.88 & 105.94
    & \underline{43.94} & \underline{41.60} & \textbf{68.54} & \underline{178.15} \\
    FMDC~\cite{wan2024fmdc}
    & WACV'24
    & 17.45 & 22.46 & 20.32
    & 88.96 & 100.94 & 12.27 & 67.90
    & 33.98 & 39.28 & \underline{71.12} & 149.19 \\
    DCFA~\cite{fan2025video}
    & ICCV'25
    & 17.98 & 24.13 & 15.92
    & 75.73 & 71.18 & 37.23 & 79.15
    & 39.36 & \textbf{45.34} & 74.53 & 148.83 \\
    \ourso
    & -
    & \textbf{6.92} & \textbf{8.42} & \textbf{8.72}
    & \underline{96.05} & 98.93 & \textbf{35.81} & \textbf{122.54}
    & \textbf{43.01} & 49.05 & 78.00 & \textbf{174.90} \\

    \bottomrule
  \end{tabular}%
  }
  \vspace{-1em}
\end{table*}

\noindent\textbf{Motion feature fusion.}
The directional and magnitude embeddings are combined to form a 128-channel motion feature map
$T\in\mathbb{R}^{128\times h\times w}$:
\begin{equation}
    T
    =
    \mathcal{P}_{\mathrm{fuse}}
    \left(
        [\phi_{\mathrm{dir}};\phi_{\mathrm{mag}}]
    \right),
\end{equation}
where $\mathcal{P}_{\mathrm{fuse}}$ consists of a linear layer followed by LayerNorm and GELU.
Omitting the frame superscript, we incorporate the encoded motion representation $T$ into the descriptor feature map $F\in\mathbb{R}^{C\times h\times w}$ through residual fusion:
\begin{equation}
    F_{\mathrm{enh}}
    =
    F
    +
    \mathrm{Conv}_{1\times1}
    \left([F;T]\right),
    \label{eq:motion_fusion}
\end{equation}
The convolution is zero-initialized, allowing the network to progressively learn how much explicit motion information should be incorporated into the descriptor representation.

\subsection{Geometry-Aware Flow Reasoning}
\label{sec:GAFR}

After pedestrian descriptors are extracted by Precise RoI Pooling~\cite{jiang2018acquisition}, VIC requires determining which observations correspond to the same pedestrian and which represent pedestrian inflow or outflow.
Descriptor similarity alone can remain ambiguous when photometric appearance is unavailable.
We therefore introduce \emph{Geometry-Aware Flow Reasoning (GAFR)}, which uses the sensor-observed MV field to estimate where each pedestrian should appear in the paired frame and incorporates this geometric consistency directly into OT-based matching.

\noindent\textbf{Motion-derived geometric prior.}
Consider pedestrian $i$ at
$p_i^a=(x_i^a,y_i^a)$
in frame $I^a$ and candidate pedestrian $j$ at
$p_j^b=(x_j^b,y_j^b)$
in frame $I^b$, where the frames are separated by
$\Delta=|b-a|$.
Let $m_i=(m_{x,i},m_{y,i})$ denote the MV obtained by bilinear interpolation at $p_i^a$.
We use this motion to project the expected location of pedestrian $i$ in frame $I^b$:
\begin{equation}
    \hat{p}_i^b
    =
    p_i^a
    +
    \Delta\,s\odot m_i,
    \label{eq:motion_projection}
\end{equation}
where $\odot$ denotes element-wise multiplication.
The effective per-axis scale $s$ is initialized from a fixed sensor calibration and further adjusted by a learnable per-axis gain during training.
We then measure how consistent candidate $j$ is with this motion projection using an anisotropic Gaussian log-prior:
\begin{equation}
    \pi_{ij}
    =
    -
    \left(
        \frac{(\hat{x}_i^b-x_j^b)^2}{2\sigma_x^2}
        +
        \frac{(\hat{y}_i^b-y_j^b)^2}{2\sigma_y^2}
    \right),
    \label{eq:position_prior}
\end{equation}
where $\sigma_x$ and $\sigma_y$ control the spatial tolerance along the horizontal and vertical directions.
Thus, candidates closer to the MV-projected location receive higher geometric compatibility.

\begin{figure*}[t]
    \centering
    \includegraphics[width=.99\linewidth]{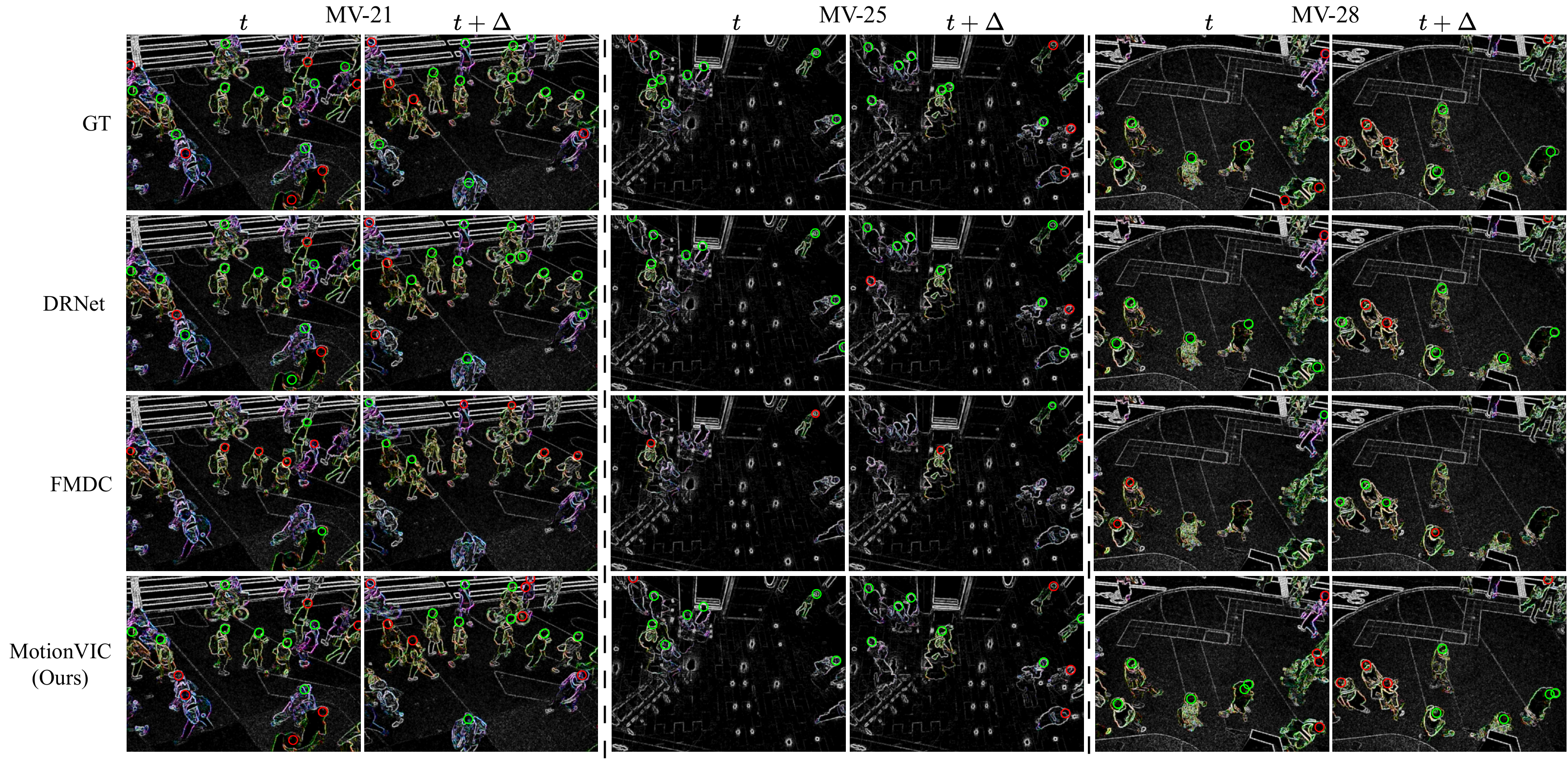}

    \vspace{-.5em}
    \caption[Qualitative inflow/outflow results on MVCrowd]{Qualitative inflow/outflow results on \oursd. We show sampled frame pairs $(t,t+\Delta)$ from MV-21, MV-25, and MV-28, covering both outdoor and indoor scenes. Green circles indicate matched pedestrians across frames, while red circles denote unmatched pedestrians contributing to outflow at $t$ or inflow at $t+\Delta$.}
    \label{fig:qualitative}
    \vspace{-1em}
\end{figure*}

\noindent\textbf{Geometry-aware OT matching.}
Let $d_i^a,d_j^b\in\mathbb{R}^{C}$ denote the corresponding pedestrian descriptors, where $C$ is the descriptor dimension.
Their descriptor affinity is combined with the geometric prior as
\begin{equation}
\begin{gathered}
    A_{ij}
    =
    \frac{(d_i^a)^{\top}d_j^b}{\sqrt{C}}, \\
    \widetilde{A}_{ij}
    =
    A_{ij}
    +
    w_{\mathrm{geo}}\pi_{ij},
\end{gathered}
\label{eq:geometry_affinity}
\end{equation}
where $w_{\mathrm{geo}}$ is a learnable weight controlling the contribution of geometric consistency.
The geometric prior is applied only to the pedestrian-to-pedestrian affinity block, after which a learnable dustbin row and column are appended to account for observations without a valid counterpart.
The resulting affinity matrix is normalized through differentiable OT using Sinkhorn iterations.
At inference, mutually consistent correspondences above the matching threshold are retained as persistent pedestrians, while unmatched observations are interpreted as outflow from the earlier frame or inflow into the later frame.
During training, the geometric prior is recomputed for both annotated locations and predicted proposals, exposing the matcher to the localization noise encountered during inference.

\subsection{Training Objective}
\label{sec:loss}

We follow the training objective of prior work~\cite{han2022drnet}.
The density head is supervised by the pixel-level density regression loss
$\mathcal{L}_{\mathrm{den}}$,
while cross-frame association is optimized using the OT assignment loss
$\mathcal{L}_{\mathrm{match}}$
and the hard-pair loss
$\mathcal{L}_{\mathrm{hard}}$,
which suppresses high-scoring incorrect correspondences.
The complete objective is
\begin{equation}
    \mathcal{L}
    =
    w_{\mathrm{den}}\mathcal{L}_{\mathrm{den}}
    +
    w_{\mathrm{match}}
    \left(
        \mathcal{L}_{\mathrm{match}}
        +
        \mathcal{L}_{\mathrm{hard}}
    \right),
    \label{eq:total_loss}
\end{equation}
where
$w_{\mathrm{den}}$
and
$w_{\mathrm{match}}$
follow the adaptive weighting strategy of prior work~\cite{han2022drnet} to balance density estimation and cross-frame association according to their recent training performance. All proposed motion-aware components are optimized end to end through these existing objectives.

\section{Experiments}
\label{sec:experiments}

\subsection{Evaluation Metrics}
\label{sec:metrics}

Following the standard VIC evaluation protocol~\cite{han2022drnet}, we report three sequence-level counting metrics.
MAE (Mean Absolute Error) measures the average absolute difference between the predicted and ground-truth numbers of unique pedestrians.
RMSE (Root Mean Squared Error) places greater emphasis on sequences with larger counting errors.
WRAE (Weighted Relative Absolute Error) normalizes the counting error by the ground-truth count and weights each sequence according to its length, enabling comparison across sequences with different crowd sizes and durations.
Lower values indicate better performance for all three metrics.

\subsection{Implementation Details}
\label{sec:implementation}

We use an ImageNet-pretrained VGG16-FPN feature extractor followed by a density head and a descriptor head, with a descriptor dimension of 256.
The OT matcher uses 100 Sinkhorn iterations and a match-score threshold of $0.2$ for hard assignment.
For MADE, we use four Fourier frequency bands and eight magnitude embeddings.
We train the network end to end with Adam for 20 epochs at an input resolution of $640\times480$, using a batch size of 6 frame pairs with temporal intervals randomly sampled from $[30,60]$ frames.
During inference, we use a fixed temporal interval of 45 frames.
We use a learning rate of $10^{-4}$ for the feature extractor, MADE, and MG-DCA, and $10^{-3}$ for the OT matcher and GAFR.
A weight decay of $10^{-5}$ is applied except to the GAFR calibration parameters, and the learning rate is exponentially decayed by $0.95$ after each epoch.
We maintain an exponential moving average of the model parameters with a decay of $0.999$ for evaluation.

\subsection{Comparison with Existing Methods}
\label{sec:sota}

We compare \ours with representative MOT and VIC methods on the \oursd dataset. The MOT baselines include HeadHunter~\cite{sundararaman2021tracking}, ByteTrack~\cite{zhang2022bytetrack}, BOT-SORT~\cite{aharon2022botsort}, OC-SORT~\cite{cao2023ocsort}, and SparseTrack~\cite{liu2023sparsetrack}. We further compare against VIC methods including DRNet~\cite{han2022drnet}, FMDC~\cite{wan2024fmdc}, and DCFA~\cite{fan2025video}.
Some recent VIC methods are excluded because either their implementations are unavailable or they depend on separately trained RGB head localizers that cannot be directly transferred to the MVS modality.
We provide detailed exclusion criteria in the supplementary material.
All methods are evaluated under the same test split using MAE, RMSE, and WRAE.

As shown in Table~\ref{tab:combined}, \ours achieves the best performance across all three counting metrics, with an MAE of 6.92, RMSE of 8.42, and WRAE of 8.72. Among the competing methods, SparseTrack achieves the second-best MAE and RMSE with 8.25 and 10.45, respectively, while DRNet obtains the second-best WRAE of 10.43. Compared with these strongest competing results, \ours reduces MAE by 1.33, RMSE by 2.03, and WRAE by 1.71. The scene-level predictions further show that \ours maintains relatively stable performance across the eight test sequences, with an absolute counting error below 13 pedestrians for every scene.
In contrast, several baselines exhibit substantially larger deviations on particular sequences, especially on MV-21, MV-22, MV-24, and MV-28. \ours also achieves the best scene-level prediction on MV-23, MV-24, MV-25, and MV-28.
These results indicate that explicitly exploiting sensor-observed motion improves the reliability of video-level individual counting when photometric appearance cues are unavailable.

\begin{table}[t]
\caption{
Ablation study on the contribution of GAFR, MADE, and MG-DCA.
The full model achieves the best MAE and RMSE with a comparable WRAE.
The best results are marked in \textbf{bold}.
}
\vspace{-1em}
\centering
\resizebox{\columnwidth}{!}{
\renewcommand{\arraystretch}{1}
\begin{tabular}{@{}cccccc@{}}
\toprule
GAFR & MADE & MG-DCA
& MAE$\downarrow$
& RMSE$\downarrow$
& WRAE$\downarrow$ \\
\midrule
\ccross & \ccross & \ccross
& 11.62 & 15.25 & 10.97 \\
\ccheck & \ccross & \ccross
& 8.04 & 8.90 & 11.14 \\
\ccheck & \ccheck & \ccross
& 7.08 & 9.54 & \textbf{8.67} \\
\ccheck & \ccheck & \ccheck
& \textbf{6.92} & \textbf{8.42} & 8.72 \\
\bottomrule
\end{tabular}
}
\vspace{-1.em}
\label{tab:ablation}
\end{table}

\noindent\textbf{Qualitative results.}
Fig.~\ref{fig:qualitative} visualizes cross-frame association and inflow/outflow estimation on representative \oursd sequences.
Despite sparse observations and the absence of photometric appearance, \ours maintains consistent pedestrian correspondences across both indoor and outdoor scenes.
The results further show that motion cues remain informative under different crowd densities, enabling reliable identification of persistent and unmatched pedestrians across frames.

\subsection{Ablation Study}
\label{sec:ablation}
\begin{table}[ht!]
  \caption{Sequence-level statistics and dataset splits of \oursd.}
  \vspace{-1em}
  \label{tab:dataset_detail}
  \centering
  \begin{tabularx}{\linewidth}{@{}XXXXXX@{}}
    \toprule
    Split & Name & Scenario & \#Frames & \#Tracks & \#Boxes \\
    \midrule
    
    \multirow{7}{*}{Train}
    & MV-01 & outdoor & 1,501 & 107 & 17,278 \\
    & MV-02 & outdoor & 1,501 & 102 & 18,257 \\
    & MV-03 & outdoor & 1,501 & 96 & 15,013 \\
    & MV-04 & indoor  & 1,506 & 52 & 11,539 \\
    & MV-05 & indoor  & 1,500 & 29 & 6,930 \\
    & MV-06 & outdoor & 3,002 & 171 & 39,846 \\
    & MV-07 & outdoor & 3,002 & 158 & 34,422 \\
    
    \midrule
    \multirow{3}{*}{Val.}
    & MV-11 & outdoor & 1,501 & 107 & 15,835 \\
    & MV-12 & indoor  & 3,002 & 65 & 12,961 \\
    & MV-13 & outdoor & 1,506 & 57 & 9,275 \\
    
    \midrule
    \multirow{8}{*}{Test}
    & MV-21 & outdoor & 1,500 & 109 & 13,191 \\
    & MV-22 & outdoor & 1,456 & 111 & 15,628 \\
    & MV-23 & outdoor & 1,501 & 35 & 5,598 \\
    & MV-24 & outdoor & 1,501 & 119 & 22,936 \\
    & MV-25 & indoor  & 1,500 & 42 & 8,759 \\
    & MV-26 & indoor  & 1,500 & 45 & 10,090 \\
    & MV-27 & indoor  & 3,002 & 66 & 12,419 \\
    & MV-28 & outdoor & 3,002 & 166 & 36,428 \\
    
    \midrule
    Total & - & - & 34,484 & 1,637 & 306,405 \\
    \bottomrule
    \end{tabularx}
  \vspace{-1.5em}
\end{table}

We evaluate the contribution of GAFR, MADE, and MG-DCA by progressively adding them to the baseline model. As shown in Table~\ref{tab:ablation}, introducing GAFR substantially reduces MAE from 11.62 to 8.04 and RMSE from 15.25 to 8.90. This indicates that incorporating MV-derived geometric consistency into OT matching effectively reduces large counting errors caused by ambiguous descriptor correspondences, although WRAE slightly increases from 10.97 to 11.14.
Adding MADE further improves MAE to 7.08 and WRAE to 8.67, showing that explicitly encoding motion direction and magnitude provides complementary information for pedestrian association. While RMSE increases slightly to 9.54 at this stage, incorporating MG-DCA reduces RMSE to 8.42 and MAE to 6.92 while keeping WRAE comparable. Compared with the baseline, \ours reduces MAE by 4.70, RMSE by 6.83, and WRAE by 2.25. These results suggest that the three components provide complementary motion cues at the matching, descriptor, and cross-frame feature levels, with their combination yielding the most reliable video-level counting performance.

\section{Conclusion}
\label{sec:conclusion}

We presented \ours, a motion-driven VIC framework for appearance-free individual counting, together with \oursd, the first appearance-free VIC dataset and benchmark, to the best of our knowledge.
Through this work, we identified \emph{cross-frame association ambiguity} as a core challenge when photometric appearance is unavailable.
Without appearance cues, pedestrian descriptors become less discriminative, making cross-frame correspondences difficult to establish.
To address it, MG-DCA guides cross-frame feature interaction through motion-projected sampling, MADE encodes MV direction and magnitude into pedestrian descriptors, and GAFR incorporates motion-derived geometric consistency into optimal-transport matching.
Our experiments on \oursd show that \ours outperforms all evaluated MOT and VIC methods across all three counting metrics.
We believe that explicitly exploiting structured sensor-observed motion offers a useful direction for reliable visual association when photometric appearance cues are unavailable.

%%%%%%%%% REFERENCES
{\small
\bibliographystyle{ieee_fullname}
\bibliography{main}
}

\end{document}